\documentclass{article}

\usepackage{microtype}

\usepackage{graphicx}
\usepackage{booktabs}
\usepackage{amsmath}
\usepackage{amssymb}
\usepackage{float}
\usepackage[hyperfootnotes=false]{hyperref}
\usepackage{xurl}
\usepackage{placeins}
\usepackage{array}

\usepackage[accepted]{icml2024}

\graphicspath{{figures/}}
\icmltitlerunning{\scriptsize Layer-wise LoRA Rank Allocation}
\newcommand{\NumLoraParameters}{5,898,240}
\newcommand{\TrainablePercent}{0.147\%}
\newcommand{\BaseIFEval}{80.04}
\newcommand{\BaseGSM}{88.10}
\newcommand{\NegativeFinalCells}{15}
\newcommand{\UniformIFForgetting}{0.74}

\newcommand{\MiddleMathNet}{+0.30}

\newcommand{\SelectedManualConfig}{\textsc{Middle-heavy}}

\newcommand{\IM}{I$\rightarrow$M}
\newcommand{\MI}{M$\rightarrow$I}
\newcommand{\para}[1]{\par\noindent\textbf{#1}\enspace\ignorespaces}
\newcommand{\tblfont}{\small\renewcommand{\arraystretch}{1.16}}
\hypersetup{
  pdfsubject={Rank allocation and retention during sequential adaptation of a language model},
  pdfkeywords={LoRA, continual learning, rank allocation, sequential fine-tuning, QLoRA}
}
\makeatletter
\renewcommand{\Notice@String}{ORCID (M.C.M.) \href{https://orcid.org/0009-0009-4542-6236}{0009-0009-4542-6236}.\par\ICML@appearing}
\makeatother

\renewenvironment{abstract}{%
  \par\noindent\hfill
  \begin{minipage}{0.90\textwidth}
    {\centering\large\bfseries\abstractname\par}
    \vspace{6pt}
    \fontsize{10.95}{13.4}\selectfont
    \noindent\ignorespaces
}{%
  \par\end{minipage}\hfill\null\par
}

\begin{document}
\raggedbottom
\twocolumn[
\icmltitle{Where Should the LoRA Rank Go?\\
Layer-wise Capacity Placement under Sequential Fine-Tuning}

\begin{icmlauthorlist}
\icmlauthor{Matheus Costa Monteiro}{pcs}
\icmlauthor{Marcos Pires Matubara}{pme}
\end{icmlauthorlist}
\icmlcorrespondingauthor{Matheus Costa Monteiro}{\mbox{\href{mailto:mcostamonteiro@usp.br}{mcostamonteiro@usp.br}}}
\icmlaffiliation{pcs}{Department of Computer Engineering and Digital Systems, Escola Politécnica, University of São Paulo (USP), São Paulo, Brazil.\enspace}
\icmlaffiliation{pme}{Department of Mechanical Engineering, Escola Politécnica, University of São Paulo (USP), São Paulo, Brazil}
\vskip 0.23in
\begin{abstract}
Does moving a fixed budget of low-rank adaptation (LoRA) parameters across Transformer layers change what a model retains during sequential fine-tuning? We compare uniform ranks with three allocations that concentrate rank in the early, middle or late third of Qwen3-4B-Instruct-2507. Each uses 5,898,240 trainable parameters. We train one adapter per run on instruction following and mathematics in both orders. When instructions come first, subsequent mathematics training reduces IFEval accuracy by 0.74 percentage points with uniform ranks and by 1.85, 2.03 and 3.14 points with early, middle and late concentration. In the reverse order, changes on GSM8K range from $-0.45$ to $+0.30$ points. All eight first-task scores fall below the initial checkpoint after the first stage. For each allocation, both benchmarks finish higher when their corresponding task comes last, yet 15 of 16 final scores remain below baseline. These single-seed results distinguish retention from initial transfer and give no consistent advantage to concentrating rank in one region.
\end{abstract}
\vskip 15pt
]
\printAffiliationsAndNotice{}

\section{Introduction}
A language model that follows formatting instructions may also solve arithmetic problems. Suppose we adapt it first to constrained responses and then to worked solutions. If it now ignores a word limit, when did its instruction following deteriorate? A final score alone cannot tell us. The first stage itself may already have reduced test accuracy.

Low-rank adaptation (LoRA) freezes the model weights and learns a small update to each selected matrix \citep{hu2022lora}. The rank limits how many independent directions that update can use. At a fixed parameter count, a larger rank in one part of the network must be paid for by smaller ranks elsewhere. A uniform allocation spends equally at each depth. Concentrating rank lets a smaller set of blocks change in more directions.

An early update changes features that many later blocks can transform. A late update has fewer intervening blocks before the output. Training order may matter because the second task updates parameters that the first task has already changed. These observations motivate a comparison but do not predict which blocks will retain a given skill.

We ask whether moving rank changes the measured response to each training stage. Our first comparison keeps the order fixed and varies where the rank goes. Our second keeps rank placement fixed and asks whether each benchmark finishes higher when its task comes first or last.

\begin{figure*}[!t]
\centering
\includegraphics[width=.97\linewidth]{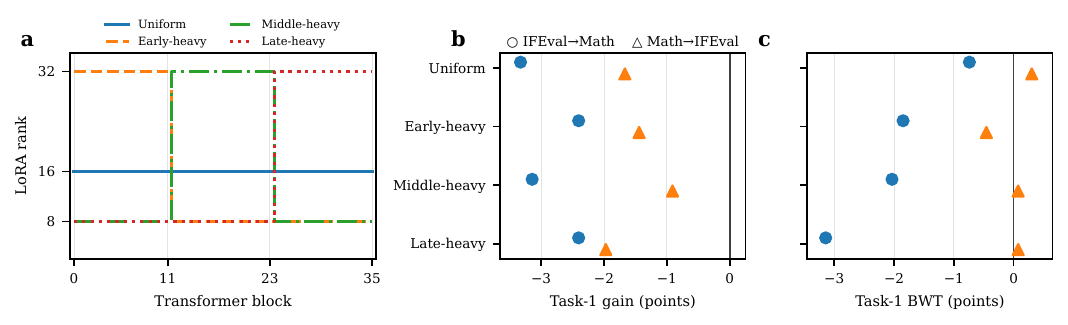}
\caption{\textbf{Rank, acquisition and retention at seed 42.} Panel a shows rank by block. Each row of panels b and c gives the first task's change during its own stage ($A_f$) and during the next stage ($B_f$). Circles use IFEval for \IM{}. Triangles use GSM8K for \MI{}. Vertical lines mark zero change.}\label{fig:summary}
\end{figure*}

\section{Related work}
\para{Sequential learning.}
Interference can occur when successive objectives modify shared weights \citep{mccloskey1989catastrophic}. Backward transfer measures how performance on a previous task changes after later training \citep{lopezpaz2017gem}. O-LoRA separates tasks into orthogonal low-rank subspaces \citep{wang2023orthogonal}. Here both tasks update the same adapter, so we can measure the behavior of an unprotected update.

\para{Efficient adaptation.}
LoRA reduces the trainable parameter count. QLoRA also reduces the storage cost of the frozen backbone through quantization \citep{dettmers2023qlora}. All our conditions use the same quantized checkpoint. The comparison therefore concerns where to allocate trainable parameters within that setting.

\para{Rank allocation.}
AdaLoRA prunes singular components by importance \citep{zhang2023adalora}. dEBORA uses bilevel optimization to choose ranks \citep{zangrando2025debora}, and StatLoRA uses statistical tests on components \citep{gao2026stat}. A recent controlled study found no reliable gain from a searched mixture of layer signals over uniform allocation \citep{rudra2026searched}. Our complementary question concerns the trajectory of one adapter across two tasks. Prescribing three simple patterns lets us move the same excess rank between regions without fitting a ranking rule. Each run has the same target matrices and the same LoRA multiplier. The uniform reference tests whether concentrating rank is useful at all.
\section{Experimental design}
\label{sec:design}
\subsection{A fixed budget across depth}
We use Qwen3-4B-Instruct-2507 \citep{qwen3report,qwenmodel}, a model already tuned to follow instructions. Its 36 Transformer blocks form three contiguous regions, indexed 0 to 11, 12 to 23 and 24 to 35. In every block we adapt only the query and value projections. The key, output and feedforward matrices stay frozen.

For a projection $W\in\mathbb{R}^{m\times n}$ in block $\ell$, the adapter supplies the update
\begin{equation}
\Delta W=(\alpha_\ell/r_\ell)BA,
\quad B\in\mathbb{R}^{m\times r_\ell},\quad A\in\mathbb{R}^{r_\ell\times n}.
\end{equation}
Both factors together contain $r_\ell(m+n)$ parameters. The query and value projections both receive 2,560 inputs and have 4,096 and 1,024 outputs, respectively. Together they cost $10{,}240r_\ell$ parameters per block. With the same rank assigned to each block within a region,
\begin{equation}
C=12\cdot 10{,}240\,(r_E+r_M+r_L).
\end{equation}
Each row of Table~\ref{tab:ranks} sums to 48 across regions. This gives exactly \NumLoraParameters{} trainable parameters across 72 modules, or \TrainablePercent{} of the 4.02 billion reference parameters. We use LoRA with $\alpha_\ell=r_\ell$ and dropout 0.05. Fixing this multiplier does not force equal update norms.

\begin{table}[!htb]
\caption{Rank per block in each third of the network.}\label{tab:ranks}
\smallskip
\centering\tblfont\setlength{\tabcolsep}{3.4pt}
\begin{tabular}{lrrrr}
\toprule
Allocation & Early & Middle & Late & Parameters \\
\midrule
Uniform & 16 & 16 & 16 & 5,898,240 \\
Early-heavy & 32 & 8 & 8 & 5,898,240 \\
Middle-heavy & 8 & 32 & 8 & 5,898,240 \\
Late-heavy & 8 & 8 & 32 & 5,898,240 \\
\bottomrule
\end{tabular}

\end{table}

\subsection{Two orders and three stages}
Instruction training (I) uses the filtered configuration of Argilla's IFEval-like data \citep{argillaifevallike}. Mathematics training (M) uses NuminaMath-CoT \citep{li2024numinamath}. Crossing the four allocations with \IM{} and \MI{} yields eight runs at training seed 42.

We evaluate the quantized checkpoint without an adapter at stage 0 (S0). After one epoch on the first task, we save the adapter and evaluate it at S1. We reload those weights, reset the optimizer and schedule, then train for one epoch on the second task and evaluate at S2. Stages index time and regions index depth. Ranks stay fixed throughout each run.

\begin{table*}[!t]
\caption{\textbf{First-task trajectory.} Acquisition ($A$), backward transfer ($B$) and net change ($N$) are in percentage points. The last column of each group gives the same $B$ as a net count of correct answers. The full scores appear in Table~\ref{tab:all}.}\label{tab:changes}
\smallskip
\centering\tblfont
\begin{tabular*}{\linewidth}{@{\extracolsep{\fill}}lrrrrrrrr@{}}
\toprule
&\multicolumn{4}{c}{\IM{} \quad IFEval first}&\multicolumn{4}{c}{\MI{} \quad GSM8K first}\\
\cmidrule(lr){2-5}\cmidrule(l){6-9}
Allocation & $A$ & $B$ & $N$ & $B$ (items) & $A$ & $B$ & $N$ & $B$ (items)\\
\midrule
Uniform & $-3.33$ & $-0.74$ & $-4.07$ & $-4$ & $-1.67$ & $+0.30$ & $-1.36$ & $+4$ \\
Early-heavy & $-2.40$ & $-1.85$ & $-4.25$ & $-10$ & $-1.44$ & $-0.45$ & $-1.90$ & $-6$ \\
Middle-heavy & $-3.14$ & $-2.03$ & $-5.18$ & $-11$ & $-0.91$ & $+0.08$ & $-0.83$ & $+1$ \\
Late-heavy & $-2.40$ & $-3.14$ & $-5.55$ & $-17$ & $-1.97$ & $+0.08$ & $-1.90$ & $+1$ \\
\bottomrule
\end{tabular*}
\end{table*}

\subsection{Training and evaluation}
Each task has one million supervised assistant tokens for training and 50,000 for calibration. All allocations share these splits. Appendix~\ref{sec:protocol} describes filtering, masking, packing and physical exposures. The frozen backbone uses 4-bit NormalFloat (NF4) with double quantization and BF16 computation.

At each stage we score greedy responses to all 541 IFEval prompts \citep{zhou2023ifeval} and 1,319 GSM8K test questions \citep{cobbe2021gsm8k}. IFEval gives credit only when the response passes every strict instruction check for that prompt. GSM8K compares the extracted numerical answer with the reference. The cached S0 and 16 adapter states give 17 evaluation points.

\begin{table*}[!t]
\caption{\textbf{Training a task last.} Within-run change during the task's own second stage ($C$) and the final advantage of placing it last versus first ($D$), in percentage points. Positive $D$ indicates a higher endpoint with that task last.}\label{tab:order}
\smallskip
\centering\tblfont
\begin{tabular*}{\linewidth}{@{\extracolsep{\fill}}lrrrrrr@{}}
\toprule
&\multicolumn{3}{c}{IFEval \quad I last versus I first}&\multicolumn{3}{c}{GSM8K \quad M last versus M first}\\
\cmidrule(lr){2-4}\cmidrule(l){5-7}
Allocation& $C_\mathrm{I}$ & $D_\mathrm{I}$ & $D_\mathrm{I}$ (items)&$C_\mathrm{M}$ & $D_\mathrm{M}$ & $D_\mathrm{M}$ (items)\\
\midrule
Uniform & $-4.07$ & $+0.18$ & $+1$ & $-0.45$ & $+0.68$ & $+9$ \\
Early-heavy & $-2.22$ & $+1.85$ & $+10$ & $-0.30$ & $+1.59$ & $+21$ \\
Middle-heavy & $-2.59$ & $+2.03$ & $+11$ & $+0.08$ & $+1.14$ & $+15$ \\
Late-heavy & $-2.22$ & $+3.70$ & $+20$ & $-0.61$ & $+0.68$ & $+9$ \\
\bottomrule
\end{tabular*}
\end{table*}

\subsection{What each score change measures}
Write $S_i^t$ for accuracy in percent on benchmark $i$ at stage $t$. For the benchmark associated with the first task $f$, define acquisition $A_f$, backward transfer $B_f$ and net change $N_f$ in percentage points.
\begin{align}
 A_f &= S_f^1-S_f^0,& B_f &= S_f^2-S_f^1,\\
 N_f &= S_f^2-S_f^0 = A_f+B_f.&&
\end{align}
Negative $A_f$ indicates that the first external score drops during training on its own source. A negative $B_f$ means that the score falls during the second stage. Both quantities can be negative in the same run.

\section{Results}
\label{sec:results}
\noindent The initial checkpoint satisfies all constraints on 433 of 541 IFEval prompts (\BaseIFEval\%) and correctly answers 1,162 of 1,319 GSM8K questions (\BaseGSM\%). Table~\ref{tab:changes} separates the two stages of the first task's trajectory. Differences use unrounded scores. Counts are net differences in the number correct, so they cannot identify which individual items changed outcome.

\subsection{The first stage already incurs a loss}
All eight values of $A$ are negative (Figure~\ref{fig:summary}b). With instructions first, the absolute decline ranges from 13 to 18 correct prompts. With mathematics first, it ranges from 12 to 26 correct answers. In these runs, the first stage never produces an external gain that can explain a subsequent return toward baseline.

The uniform \IM{} run illustrates why the distinction matters. IFEval goes from 433 to 415 to 411 correct. Calling the entire 22-prompt decline forgetting during mathematics training would attribute 18 prompts to the wrong stage. The net loss after the switch is four.

\begin{table*}[!t]
\caption{\textbf{Calibration and external change.} $R$ is the mean relative NLL reduction across tasks (\%). $\bar N$ is the mean final change on the two benchmarks (percentage points). $U$ includes a retention penalty.}\label{tab:nll}
\smallskip
\centering\tblfont
\begin{tabular*}{.90\linewidth}{@{\extracolsep{\fill}}lrrrrr@{}}
\toprule
&\multicolumn{2}{c}{\IM}&\multicolumn{2}{c}{\MI}& Both orders\\
\cmidrule(lr){2-3}\cmidrule(lr){4-5}\cmidrule(l){6-6}
Allocation& $R$ & $\bar N$ & $R$ & $\bar N$ & Mean $U$\\
\midrule
Uniform & 14.508 & $-2.37$ & 14.751 & $-2.62$ & 14.507\textsuperscript{*} \\
Early-heavy & 14.438 & $-2.28$ & 14.594 & $-2.15$ & 14.439 \\
Middle-heavy & 14.444 & $-2.44$ & 14.785 & $-1.99$ & 14.469 \\
Late-heavy & 14.433 & $-3.38$ & 14.661 & $-1.87$ & 14.440 \\
\bottomrule
\end{tabular*}
\par\smallskip\raggedright\footnotesize
\textsuperscript{*}The original manuscript reports the uniform comparison. The released selection record contains the penalty inputs only for the three eligible patterns. The two uniform $R$ values alone cannot recover its penalized utility.
\end{table*}

\subsection{Placement and first-task retention}
With instructions first, uniform ranks have the smallest additional loss ($-\UniformIFForgetting$ points). Among the concentrated patterns, moving the high rank from early to middle to late blocks yields losses of 10, 11 and 17 prompts (Figure~\ref{fig:summary}c). The early and middle losses differ by one prompt. Early and late both start the second stage at 420, then end seven prompts apart.

Acquisition and retention also offset each other. Early concentration starts the second stage five prompts ahead of uniform, then loses six more prompts than uniform. The final totals differ by just one. A ranking based on retention alone thus overstates the final separation.

With mathematics first, uniform gains four correct answers during instruction training. Early concentration loses six, while middle and late each gain one. Middle finishes highest at 1,151 correct (87.26\%), even though uniform has the largest positive $B$. Middle's advantage comes from its smaller initial decline.

\pagebreak[3]
\subsection{Comparing orders on a common test}
Reversing order changes which benchmark defines $B$. To compare like with like, we hold both the allocation and the benchmark $i$ fixed. Let $L$ denote the run in which the associated task is last, and $F$ the run in which it is first. We compute
\begin{equation}
D_i=S_{i,L}^{2}-S_{i,F}^{2},\qquad
C_i=S_{i,L}^{2}-S_{i,L}^{1}.
\end{equation}
$D_i$ compares two final models. $C_i$ measures change within one run while training on the second task. These quantities answer different questions.

Every $D$ in Table~\ref{tab:order} is positive. At fixed allocation, IFEval ends 1 to 20 correct prompts higher with instructions last. GSM8K ends 9 to 21 questions higher with mathematics last. Yet seven of eight $C$ values are negative. A higher final score across orders can coexist with a decline within the second stage.

\subsection{A higher endpoint can follow a decline}
With late concentration, instruction training in \MI{} takes IFEval from 435 to 423 correct. That is a loss of 12 during the instruction stage, but 423 still exceeds the 403 obtained when instructions come first. The order contrast is therefore $+20$ prompts even as the within-stage change is negative. It compares two complete training histories.

Relative to S0, \NegativeFinalCells{} of 16 final scores decline. The sole gain occurs on GSM8K with middle concentration in \IM{} ($\MiddleMathNet$ points). The score is already three answers above baseline at S1, before mathematics training. The net increment during mathematics training is one answer.

\subsection{Calibration and external performance}
Calibration measures the negative log-likelihood (NLL) of held-out assistant tokens given their preceding context. For task $i$, let $\ell_i^t$ be this loss at stage $t$. Define the relative reduction $R_i=100(1-\ell_i^2/\ell_i^0)$ and the first-task penalty $P_f=100\max(0,\ell_f^2/\ell_f^1-1)$. The calibration rule computes
\begin{equation}
U=(R_\mathrm{I}+R_\mathrm{M}-P_f)/2
\end{equation}
and averages $U$ over orders. Only the three concentrated patterns are eligible. The rule selects \SelectedManualConfig{} without using external scores. The reported reference value for uniform exceeds all three eligible utilities (Table~\ref{tab:nll}). Middle leads late by only 0.029 units. Selection provides no independent test of the chosen allocation.

\section{Discussion}
\para{What calibration misses.}
Mean calibration NLL falls in every run while mean external accuracy declines. A model can assign higher probability to the wording of a worked solution without changing the number it generates. Likewise, a single missed formatting constraint can invalidate an otherwise plausible response. The training sources and benchmark prompts also differ. These are possible explanations for the discrepancy. Aggregate scores do not identify which explanation applies to an individual response.

\para{Why the direction might change.}
Later blocks could affect output format more directly, while earlier updates could alter representations used by both tasks. No representation probes or gradient measurements are available here. Even the monotone IFEval pattern involves only three placements and a one-prompt gap between two of them.

\para{A practical implication.}
For a system that must follow instructions after math updates, the uniform run shows the smallest additional loss. Retaining S0 as a deployment option would still give higher IFEval accuracy than any final adapter here.

\section{Limitations}
A single seed cannot measure training variance. One correct item is 0.185 points on IFEval or 0.076 on GSM8K. Aggregate counts preclude paired item tests. The eight order comparisons share prompts and a checkpoint and cannot be treated as independent trials.

\pagebreak[3]
The instruction-tuned model starts near the top of both score ranges. We test two tasks, two projections and one budget. Without higher-precision or full fine-tuning controls, we cannot isolate the role of NF4. Changing rank also changes factor shapes and potentially optimization. Distributed training repeats a sequence per task (Appendix~\ref{sec:protocol}).

\section{Conclusion}
Rank placement coincides with a 2.40-point spread in backward transfer on IFEval and a 0.76-point spread on GSM8K. Uniform loses the least on instructions, while middle finishes highest on mathematics. No region wins consistently. Replication across seeds and a BF16 control are needed before recommending a placement rule.

\section*{Research provenance}
\noindent This study originated in PCS5022, Neural Networks and Deep Learning, at Escola Politécnica, University of São Paulo, in 2026. The present analysis uses the original eight training runs. The comparisons of task order at a fixed benchmark and the decomposition into net item counts are secondary analyses of those runs.

\begingroup
\raggedright
\renewcommand{\bibfont}{\small}
\setlength{\bibsep}{7pt}
\interlinepenalty=10000
\bibliographystyle{icml2024}
\bibliography{references}
\endgroup

\onecolumn
\appendix
\section{Complete benchmark trajectories}
\label{sec:all}
\begin{figure}[!ht]
\centering
\includegraphics[width=.735\linewidth]{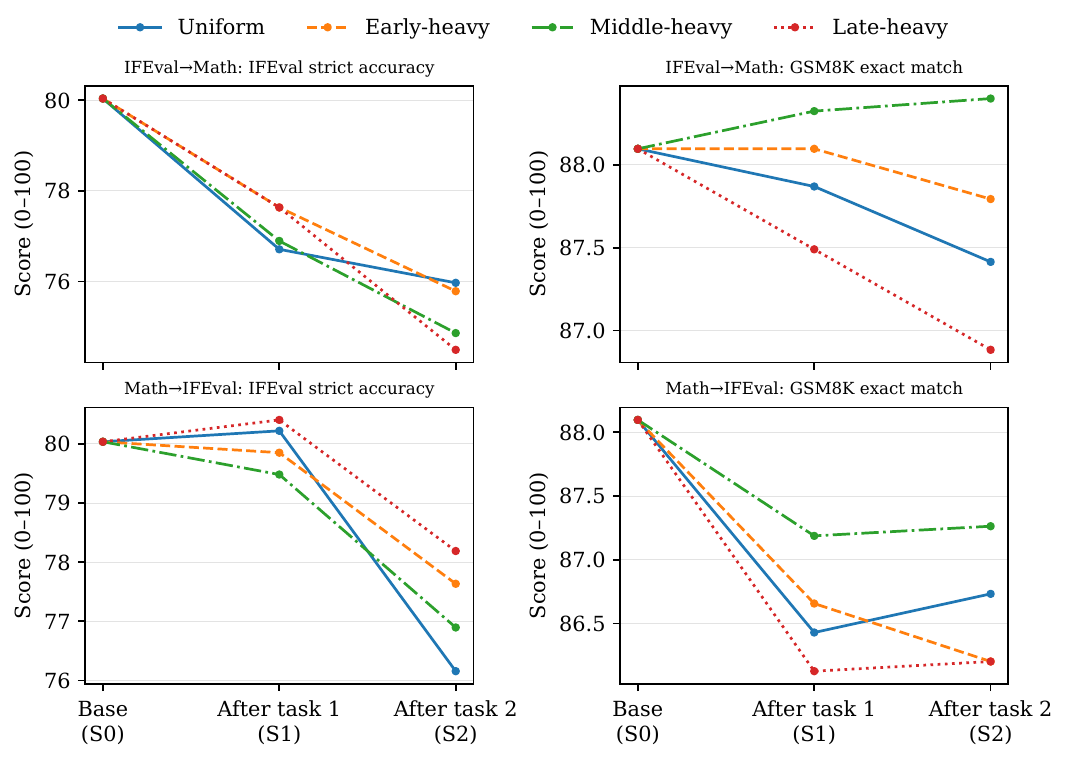}
\caption{\textbf{Absolute accuracy at each stage.} The top row trains on instructions, then mathematics. The bottom row reverses the order. Order labels use IFEval as shorthand for training on IFEval-like data. Vertical scales differ across panels.}\label{fig:paths}
\end{figure}

\noindent Table~\ref{tab:all} reports the absolute scores from which the main contrasts are calculated. In Figure~\ref{fig:paths}, reading across a row follows one order on both benchmarks. Reading down a column compares two histories on the same benchmark.

\begin{table}[!ht]
\caption{\textbf{All eight protocols at seed 42.} Base denotes S0, shared across rows. S1 follows the first training stage and S2 follows the second. IFEval reports strict prompt accuracy and GSM8K reports numeric exact match, both in percent. $\mathrm{BWT}_1$ is $B_f$ in Table~\ref{tab:changes}. Subtracting rounded entries can differ by 0.01 from reported differences.}\label{tab:all}
\smallskip
\centering
\renewcommand{\arraystretch}{1.16}\setlength{\tabcolsep}{7pt}
\begin{tabular}{llrrrrrrr}
\toprule
Allocation & Order & \multicolumn{3}{c}{IFEval} & \multicolumn{3}{c}{GSM8K} & $\mathrm{BWT}_1$ \\
\cmidrule(lr){3-5}\cmidrule(lr){6-8}
 & & Base & S1 & S2 & Base & S1 & S2 &  \\
\midrule
Uniform & I$\rightarrow$M & 80.04 & 76.71 & 75.97 & 88.10 & 87.87 & 87.41 & -0.74 \\
Uniform & M$\rightarrow$I & 80.04 & 80.22 & 76.16 & 88.10 & 86.43 & 86.73 & +0.30 \\
Early-heavy & I$\rightarrow$M & 80.04 & 77.63 & 75.79 & 88.10 & 88.10 & 87.79 & -1.85 \\
Early-heavy & M$\rightarrow$I & 80.04 & 79.85 & 77.63 & 88.10 & 86.66 & 86.20 & -0.45 \\
Middle-heavy & I$\rightarrow$M & 80.04 & 76.89 & 74.86 & 88.10 & 88.32 & 88.40 & -2.03 \\
Middle-heavy & M$\rightarrow$I & 80.04 & 79.48 & 76.89 & 88.10 & 87.19 & 87.26 & +0.08 \\
Late-heavy & I$\rightarrow$M & 80.04 & 77.63 & 74.49 & 88.10 & 87.49 & 86.88 & -3.14 \\
Late-heavy & M$\rightarrow$I & 80.04 & 80.41 & 78.19 & 88.10 & 86.13 & 86.20 & +0.08 \\
\bottomrule
\end{tabular}

\end{table}

\para{Reading a trajectory.}
The lower right panel shows two configurations converging at the same final GSM8K count. Early goes from 1,143 to 1,137 and late from 1,136 to 1,137. An identical endpoint can conceal opposite changes during the second stage.

\para{Reading an endpoint.}
In the upper row, uniform gives the highest final IFEval score while middle gives the highest GSM8K score. In the lower row, late leads on IFEval and middle on GSM8K. The preferred allocation depends on which endpoint matters.
\twocolumn
\setlength{\intextsep}{7pt plus 2pt minus 2pt}
\brokenpenalty=10000
\section{Protocol and reproducibility}
\label{sec:protocol}
\subsection{Data preparation}
We compare instruction prompts with the 541 official IFEval prompts and math problems with the 8,792 combined GSM8K training and test questions. The math filter first excludes rows whose source identifies GSM8K. Text normalization applies Unicode NFKC, case folding, punctuation replacement and whitespace normalization. SHA-256 hashes identify exact matches. For approximate matches, the implementation uses 64 MinHash permutations on padded character 5-grams, a locality-sensitive hashing candidate threshold of 0.75 and exact Jaccard confirmation at 0.90 or higher. It then removes internal exact duplicates.

\begin{table}[!htb]
\caption{Exclusive removal counts before splitting. Each removal has one recorded reason.}\label{tab:filter}
\smallskip
\centering\tblfont\setlength{\tabcolsep}{2.2pt}
\begin{tabular*}{\linewidth}{@{\extracolsep{\fill}}lrr@{}}
\toprule
Rows & IFEval-like & NuminaMath\\
\midrule
Input & 56,339 & 859,494\\
GSM8K source & 0 & 7,342\\
Exact benchmark match & 0 & 7,662\\
Approximate match & 0 & 847\\
Internal duplicate & 4,741 & 57,618\\
\midrule
Retained & 51,598 & 786,025\\
\bottomrule
\end{tabular*}
\end{table}

The original audit reports zero remaining normalized exact matches to the corresponding reference sets. The public snapshot records removal totals (Table~\ref{tab:filter}), without the individual audit records. Approximate retrieval can miss pairs. Neither semantic overlap nor exposure during Qwen pretraining is ruled out.

\subsection{Token accounting and optimization}
After shuffling each source, the pipeline takes calibration examples first, then disjoint training examples, checking source hashes. It applies the checkpoint's chat template and masks the prompt prefix with label $-100$. It truncates the last example to meet each supervised budget exactly and packs training sequences up to 2,048 tokens without changing those labels.

The original run report gives 7,036 instruction and 2,302 math examples packed into 847 and 707 training sequences. Four distributed processes pad these counts to 848 and 708 for equal shard lengths. Each epoch therefore repeats one packed sequence per task. The budget counts prepared supervised positions. The precise additional token exposures depend on the repeated sequences.

One example per device and four accumulation steps across four processes give a nominal effective batch of 16. We use paged 8-bit AdamW, a peak learning rate of $2\times10^{-4}$, cosine decay, 3\% warmup, zero weight decay, gradient checkpointing and scaled dot-product attention.

\subsection{Decoding and scoring}
We pass each unmodified prompt or question as a single user message through the chat template. Greedy decoding permits 1,280 new tokens on IFEval and 512 on GSM8K. The IFEval checker uses \texttt{lm-eval} 0.4.12. The GSM8K parser prefers the last explicit final-answer match, then a number in the last boxed answer, then the last number in the response. It normalizes extracted values before comparison. A missing prediction fails. A formatting change can therefore change measured accuracy.

\subsection{Data and code availability}
The public \href{https://github.com/costadev00/low-rank-eval-catastrophic-forgetting/tree/3ba9f866a981212ed044c75aac5111bc965e2aaf}{repository at revision \texttt{3ba9f866}} contains the pipeline, configurations, lockfile and aggregate evidence. The two CSV files and \path{study_snapshot.json} in \path{paper/data/} support the score contrasts. The snapshot excludes raw generations, trained adapters, full run manifests and per-example audit logs. Recreating these requires a new run. The earlier spectral pilot produced a rank vector but supplies no sequential measurements here.

\para{Environment.}
Use Python 3.12 and the locked environment, including PyTorch 2.13.0, Transformers 5.14.1, PEFT 0.20.0, TRL 1.9.2, Accelerate 1.14.0 and bitsandbytes 0.50.0. The model revision is \texttt{cdbee75f}. Full model and dataset revisions appear in \path{configs/base.yaml} and in the snapshot.

\noindent\textbf{Reproducing the eight protocols.} From a fresh checkout, configure access to the source datasets and model, then run the following on a four-GPU host. The last command requires the resulting evaluation files and audit manifests. The separate full-study builder checks a larger matrix and is outside the scope of this report.
\par\smallskip
{\small\raggedright
\noindent\href{https://github.com/costadev00/low-rank-eval-catastrophic-forgetting}{\texttt{https://github.com/costadev00/}\allowbreak\mbox{\texttt{low-rank-eval-catastrophic-forgetting}}}\par}
\par
\begingroup
\fontsize{8.3}{9.45}\selectfont
\begin{verbatim}
git checkout \
    3ba9f866a981212ed044c75aac5111bc965e2aaf
uv sync --frozen --extra dev
uv run python scripts/prepare_data.py \
    --config configs/base.yaml
uv run accelerate launch --multi_gpu \
    --num_processes 4 \
    scripts/run_experiment_matrix.py \
    --config_dir configs \
    --configs uniform early_heavy \
        middle_heavy late_heavy \
    --orders ifeval_to_math math_to_ifeval \
    --seeds 42
uv run python scripts/analyze_results.py \
    --results_dir results --config_dir configs
uv run python scripts/build_first_paper.py \
    --paper_dir regenerated
\end{verbatim}
\endgroup

\end{document}